\documentclass[10pt,twocolumn,letterpaper]{article}

\usepackage[pagenumbers]{cvpr} 
\usepackage{csquotes}
\usepackage{algorithm}
\usepackage{algpseudocode}
\usepackage{multirow}
\usepackage{textcomp}
\usepackage{marvosym}
\usepackage{colortbl}
\usepackage{xcolor}
\usepackage{diagbox}
\usepackage{wasysym}
\usepackage{pifont}
\usepackage{setspace}
\usepackage{enumitem}
\usepackage{makecell}

\newcommand{\modelname}{\textit{DuplexWAM}\xspace}
\newcommand{\gradmodelname}{%
  \textcolor[HTML]{6D4CD9}{D}\textcolor[HTML]{6551D9}{u}\textcolor[HTML]{5758DA}{p}%
  \textcolor[HTML]{4960DA}{l}\textcolor[HTML]{3B68DB}{e}\textcolor[HTML]{346FD6}{x}%
  \textcolor[HTML]{6873A1}{W}\textcolor[HTML]{9B776D}{A}\textcolor[HTML]{CE7B38}{M}}
\newcommand{\memdit}{MemoryDiT\xspace}
\newcommand{\videodit}{VideoDiT\xspace}
\newcommand{\actiondit}{ActionDiT\xspace}
\newcommand{\task}[1]{\textsc{#1}}

\definecolor{myorange}{RGB}{255,100,3}
\definecolor{mygray}{gray}{.85}
\definecolor{mygray1}{gray}{.7}
\definecolor{mygray2}{gray}{.93}
\definecolor{mygray3}{gray}{.90}
\usepackage{tikz}
\usepackage{array}
\usepackage{graphicx}      
\usepackage{multirow}      
\usepackage{colortbl}      
\usepackage{booktabs}      
\usepackage{xcolor}        
\usepackage{caption}       
\usepackage{gensymb}
\newcolumntype{C}[1]{>{\centering\arraybackslash}p{#1}}

\usepackage{pifont}
\newcommand{\cmark}{\ding{51}\xspace}%
\newcommand{\xmark}{\ding{55}\xspace}%
\definecolor{iccvblue}{rgb}{0.21,0.49,0.74}
\definecolor{Blue}{RGB}{12, 114, 186} 
\usepackage{color, xcolor}
\usepackage{svg}
\usepackage{pifont}
\usepackage{graphicx}
\usepackage{adjustbox}
\usepackage{algorithm}
\usepackage{algpseudocode}

\usepackage{microtype}

\definecolor{cvprblue}{rgb}{0.21,0.49,0.74}
\usepackage[pagebackref,breaklinks,colorlinks,allcolors=cvprblue]{hyperref}
\usepackage[most,theorems,skins,listings]{tcolorbox}

\def\confName{CVPR}
\def\confYear{2027}

\title{\texorpdfstring{\gradmodelname}{DuplexWAM}: Memory Deserves Its Own Expert in World Action Models}

\author{%
Xinyu Wang$^{1*\ddagger}$ \quad
Yuzhuo Chen$^{2*}$ \quad
Huafeng Shi$^{2\dagger}$ \quad
Yucheng Wang$^{4}$ \quad
Ruicheng Zhang$^{1}$ \\
Zexuan Yan$^{3}$ \quad
Yinhan Zhang$^{4}$ \quad
Jiahang Tu$^{5}$ \quad
Yikun Miao$^{4}$ \quad
Songlin Tang$^{2}$ \\
Yulong Xu$^{2}$ \quad
Teng Xi$^{2}$ \quad
Guoxin Zhang$^{2}$ \quad
Yue Ma$^{4}$ \quad
Pengfei Wan$^{2}$  \\[0.6em]
$^{1}$Shenzhen International Graduate School, Tsinghua University \quad
$^{2}$KlingAI Research \\
$^{3}$Shanghai Jiao Tong University \quad
$^{4}$The Hong Kong University of Science and Technology \\
$^{5}$Zhejiang University \\[0.4em]
{\small \textbf{Project Page:} \url{https://duplex-wam.github.io/}}
}

\begin{document}

\twocolumn[{
\begin{center}
\maketitle
\vspace{-2.4em}
    \captionsetup{type=figure}
    \includegraphics[width=0.96\textwidth]{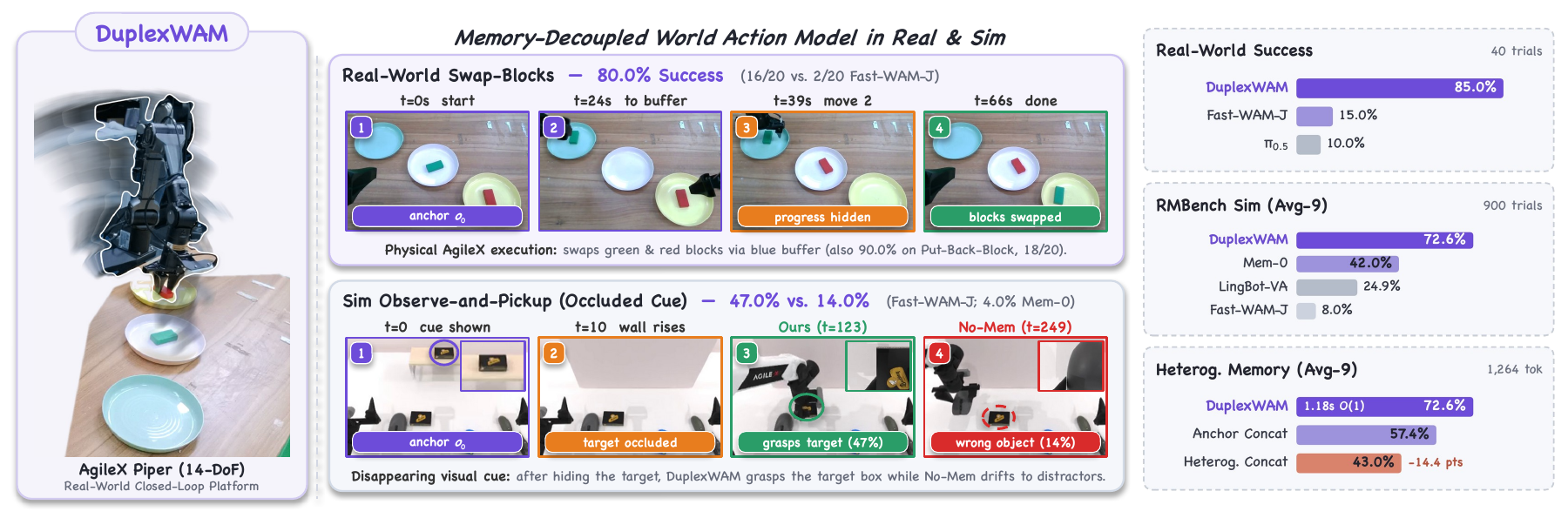}
    \vspace{-0.9em}
    \caption{\textbf{\modelname across real-world and simulated memory-dependent manipulation.}
    \textbf{Left:} Closed-loop deployment on a 14-DoF bimanual AgileX Piper platform.
    \textbf{Center:} In physical \task{Swap-Blocks} (top), \modelname tracks multi-step buffer swaps when intermediate states hide prior progress (80.0\%, 16/20 vs.\ 2/20 for Fast-WAM-J; 90.0\%, 18/20 on \task{Put-Back-Block}); in simulated \task{Observe-and-Pickup} (bottom), it recalls the $t{=}0$ target after an occluding wall rises at $t{=}10$ (47.0\% vs.\ 14.0\% for Fast-WAM-J and 4.0\% for Mem-0).
    \textbf{Right:} \modelname achieves 85.0\% real-robot success (34/40) and 72.6\% RMBench Avg-9, while routing heterogeneous memory through a single-pass cached \memdit outperforms in-backbone concatenation by 29.6 points at 1.18\,s ($\mathcal{O}(1)$) per replan.}
    \vspace{-0.6em}
    \label{fig:teaser}
\end{center}
}]

{\let\thefootnote\relax
\footnotetext{$^{*}$Equal contribution. \quad $^{\dagger}$Corresponding authors.}
\footnotetext{$^{\ddagger}$This work was conducted during the author's internship at KlingAI.}}

\begin{abstract}
World action models (WAMs) harness video generation priors for robot control, yet current-window policies break down in long-horizon manipulation when goal cues vanish or completed subtasks resemble the start. Existing memory-augmented WAMs keep history inside the video backbone, yet long-horizon memory is intrinsically heterogeneous: anchoring initial goal locations demands full-resolution spatial detail, whereas tracking multi-step progress within a bounded budget requires spatially compressed keyframes and semantic state text spread across time, both at odds with a video backbone built to denoise a contiguous, noisy current window. Forcing history through one backbone therefore either restricts memory to a few full-resolution frames that miss intermediate progress, or causes representation clash and redundant re-computation at every denoising pass. We argue that memory deserves its own expert, and present DuplexWAM: a prospective VideoDiT models only the current window, while a retrospective MemoryDiT, initialized from VideoDiT but with independent weights, joins the mixture-of-transformers (MoT) as a third expert to read the past. Using slot-indexed 3D RoPE on a bounded timeline, MemoryDiT encodes full-resolution first and recent reference frames alongside up to $K$ intermediate keyframes of region-pooled visual tokens and VLM text descriptors; because memory is clean and never attends to noisy tokens, its keys and values are computed once per replanning step and reused across all denoising steps. On RMBench, a single co-trained DuplexWAM policy reaches 72.6\% Avg-9 and ranks first on eight of nine tasks, improving over memory-free Fast-WAM-J by 64.6 points, Mem-0 by 30.6 points, co-trained LingBot-VA by 47.7 points, in-backbone anchor concatenation by 15.2 points, and in-backbone heterogeneous concatenation by 29.6 points; it also achieves 85.0\% real-robot success.
\end{abstract}

\begin{figure*}[t]
  \centering
  \includegraphics[width=\textwidth]{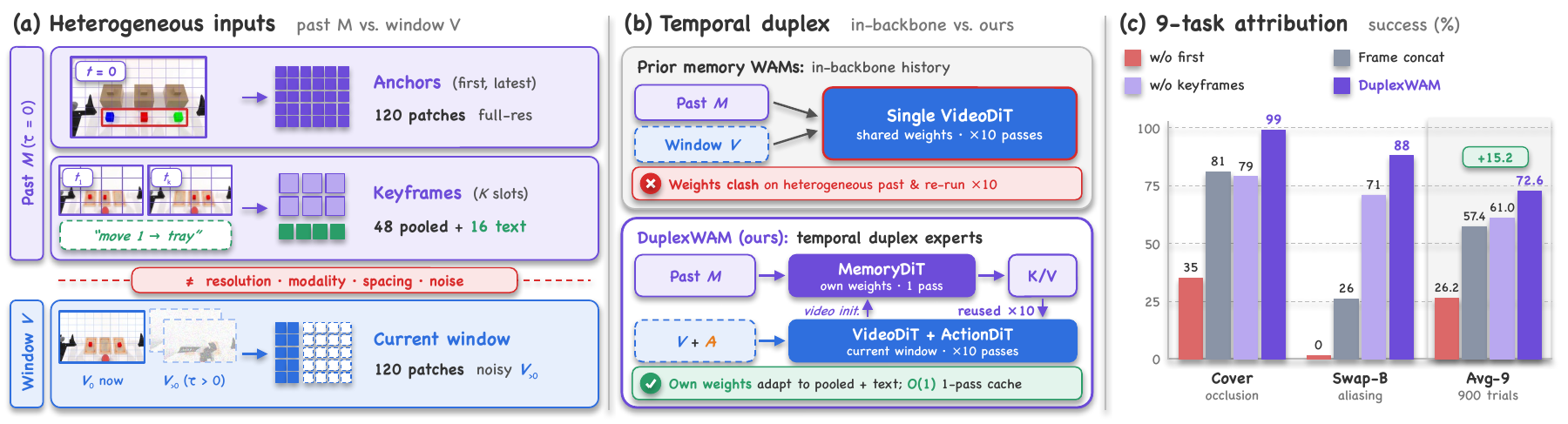}
    \vspace{-2.0em}
  \caption{\textbf{Historical heterogeneity and temporal-duplex decoupling.}
  (a)~Past memory ($\tau{=}0$) mixes full-resolution anchors with pooled visual--textual keyframes, differing sharply from the noisy current window.
  (b)~\modelname encodes memory once per replan via a dedicated, video-initialized \memdit and reuses its K/V across 10 denoising passes.
  (c)~Nine-task RMBench ablations disentangle spatial goal anchoring, expert decoupling, and multi-step progress tracking.}
    \vspace{-1.5em}
  \label{fig:heterogeneity}
\end{figure*}

\section{Introduction}
\label{sec:intro}

World action models (WAMs)~\cite{du2023unipi,wu2024gr1,hu2024vpp,li2026lingbotva,yuan2026fastwam} repurpose pretrained video diffusion generators as robot policies, and mixture-of-transformers (MoT) architectures~\cite{liang2024mot} such as Fast-WAM~\cite{yuan2026fastwam} keep closed-loop control lightweight by denoising only a short current observation window.
However, scaling WAMs to long-horizon manipulation fundamentally hinges on episodic memory: a robot that must grasp an object shown before an occluding wall rose, return a block to its starting plate, or swap blocks via a buffer tray must act on evidence that has disappeared from view (\cref{fig:teaser}, center).
In tasks such as \task{Swap-Blocks}, intermediate or post-swap scenes even look visually identical to the start, creating severe perceptual aliasing under which memory-free Fast-WAM-J fails completely (0\%) and reaches only 8.0\% Avg-9 across RMBench~\cite{chen2026rmbench} (\cref{fig:teaser}, right).

Recent memory-augmented WAMs address this limitation by carrying history inside the video backbone (\cref{fig:heterogeneity}b, top): LingBot-VA~\cite{li2026lingbotva} accumulates an episode-long key--value (KV) cache across control steps, MemoryWAM~\cite{yang2026memorywam} retains anchor frames alongside compressed gist tokens, InternW0-$\Delta$~\cite{miao2026internw0delta} prepends the first and recent frames to the current observation, and DiM-WAM~\cite{wang2026dimwam} feeds compressed event banks back into LingBot-VA's backbone.
In all of these designs, the video backbone that models the present and immediate future is also forced to encode the past as a single stream.
More fundamentally, long-horizon memory is \emph{intrinsically heterogeneous} (\cref{fig:heterogeneity}a): recalling an initial goal placement requires full-resolution spatial detail, whereas tracking multi-step task progress within a bounded budget requires observations spread over time that are spatially compressed and paired with high-level semantic state text.
Forcing such history through a single video backbone pretrained for contiguous, noisy full-resolution windows ($0{<}\tau{\le}1$) creates two fundamental conflicts:
\begin{itemize}[leftmargin=1.4em,itemsep=0pt,topsep=1pt]
\item \textbf{Representation clash \textit{v.s.}\ historical coverage:} Restricting history to homogeneous full-resolution frames (e.g., two anchors) preserves the backbone's input distribution but omits intermediate multi-step progress (capping multi-item $M(n)$ tasks at 40.5\% and \task{Swap-Blocks} at 26\% in-backbone), whereas feeding compressed keyframes and semantic text directly into the shared video weights clashes with noisy current-window latents and degrades RMBench Avg-9 from 57.4\% to 43.0\% ($M(n)$ from 40.5\% to 15.5\%; \cref{fig:teaser}, right).
\item \textbf{Redundant iterative computation over static history:} Unlike future video latents that evolve across denoising steps ($0{<}\tau{\le}1$), historical memory is static and noise-free ($\tau{=}0$); keeping it inside the video backbone needlessly lengthens the sequence across all 10 denoising passes per replan (raising latency from 1.03\,s to 1.68\,s) or grows linearly with episode length.
\end{itemize}
To resolve both conflicts by unlocking rich heterogeneous memory without disturbing current-window denoising or repeating historical computation, \textit{\textbf{we argue that memory deserves its own expert.}}

\begin{figure*}[t]
  \centering
  \includegraphics[width=0.95\textwidth]{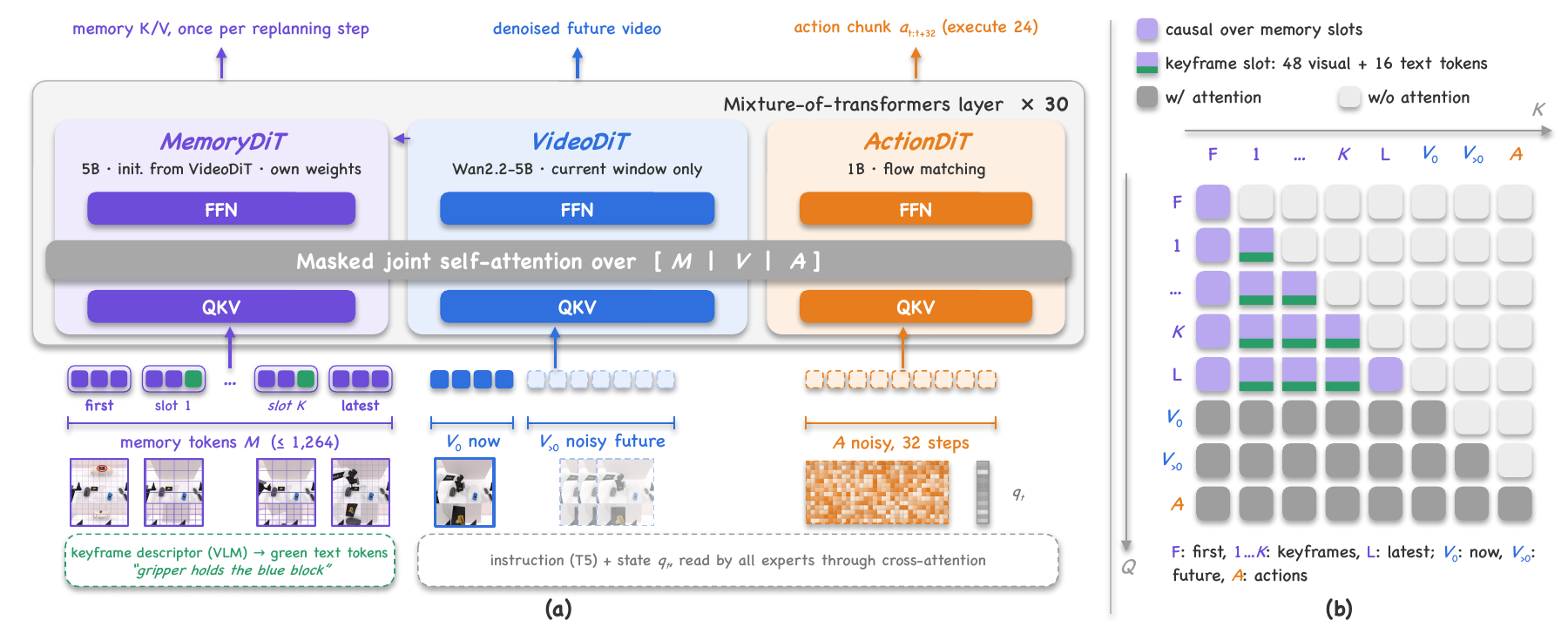}
    \vspace{-1.0em}
  \caption{\textbf{Overview of \modelname.}
  (a)~One of the 30 mixture-of-transformers layers. MemoryDiT, initialized from VideoDiT but with its own weights, reads memory tokens grouped into slots: the first frame, keyframe slots that each hold pooled visual tokens and the tokens of a VLM descriptor, and the latest frame; VideoDiT reads the current frame and noisy future video latents; ActionDiT reads noisy actions. Each expert has its own QKV and FFN, and all tokens meet in one masked joint self-attention; future video and actions are denoised jointly.
  (b)~Attention mask (rows are queries). Memory is causal over its slots, tokens within a slot (e.g., a keyframe's visual and text tokens) attend to each other, and memory never attends to video or action tokens, so its keys and values are computed once per replanning step and reused across denoising steps.
  The frames come from an \task{Observe-and-Pickup} rollout, in which the target is visible only in the first frame.}
  \label{fig:overview}
    \vspace{-1.5em}
\end{figure*}

We present \modelname, a temporal-duplex WAM that decouples the dynamic present stream and static historical stream across two video experts meeting only in layerwise shared attention (\cref{fig:heterogeneity}b, bottom; \cref{fig:overview}).
A prospective \videodit models only the current window, while a retrospective \memdit, initialized from \videodit to inherit its visual prior but equipped with independent projections and feed-forward weights, joins the MoT as a third expert to read a bounded multimodal memory of full-resolution anchors and region-pooled visual--textual keyframes.
To keep positional indices bounded as episodes grow, we organize these multimodal tokens with a slot-indexed 3D RoPE over fixed temporal slots and mosaic grid coordinates.
Because memory is clean ($\tau{=}0$) and never attends to noisy tokens, \memdit runs only once per replanning step and reuses its cached keys and values across all 10 joint denoising passes, achieving a $1.42{\times}$ speed-up over in-backbone heterogeneous concatenation (1.18\,s vs.\ 1.68\,s) at $\mathcal{O}(1)$ cost.

We evaluate \modelname in both simulation and the real world.
On RMBench, a single nine-task co-trained \modelname policy reaches 72.6\% Avg-9 and ranks first on eight tasks, outperforming memory-free Fast-WAM-J by 64.6 percentage points, co-trained LingBot-VA by 47.7 points, Mem-0~\cite{chen2026rmbench} by 30.6 points, in-backbone anchor concatenation by 15.2 points (lifting \task{Swap-Blocks} from 26\% to 88\%; \cref{fig:heterogeneity}c, \cref{fig:results}), and in-backbone heterogeneous concatenation by 29.6 points.
In physical deployment on a bimanual AgileX Piper robot across \task{Put-Back-Block} (90.0\%, 18/20) and \task{Swap-Blocks} (80.0\%, 16/20), \modelname achieves 85.0\% overall success (34/40), substantially outperforming memory-free Fast-WAM-J (15.0\%, 6/40) and $\pi_{0.5}$ (10.0\%, 4/40). In summary, our primary contributions are:
\begin{itemize}[leftmargin=1.4em,itemsep=0pt,topsep=1pt]
\item \textbf{Historical heterogeneity and temporal-duplex WAM.} We analyze the representation clash and iterative overhead of in-backbone memory, and propose \modelname, routing retrospective history through a video-initialized, weight-independent \memdit with single-pass K/V caching.
\item \textbf{Bounded multimodal memory with slot-indexed 3D RoPE.} Under an $\mathcal{O}(1)$ token budget, we pair full-resolution spatial anchors with region-pooled visual keyframes and VLM state descriptors organized on a bounded timeline via slot-indexed 3D RoPE.
\item \textbf{Sim-and-real SOTA and controlled attribution.} \modelname achieves 72.6\% Avg-9 on RMBench and 85.0\% real-robot success (34/40) on a bimanual AgileX platform, with controlled ablations disentangling the gains of expert decoupling, multimodal keyframes, and spatial anchors.
\end{itemize}

\section{Related Work}
\label{sec:related}

\noindent\textbf{World action models.}
Vision-language-action models map observations and instructions to actions with pretrained vision-language backbones~\cite{brohan2023rt2,kim2024openvla,octo2024,black2024pi0,pi2025pi05,zheng2025xvla}, and generative policies model action chunks with conditional VAEs, diffusion, or flow matching~\cite{zhao2023act,chi2023diffusionpolicy,liu2024rdt,tu2026angularfm}.
World action models instead build on video generation.
Early work plans in video space and recovers actions with inverse dynamics~\cite{du2023unipi} or uses video generative pretraining as a representation for manipulation~\cite{wu2024gr1,hu2024vpp}; more recent models denoise video and actions jointly on top of large video diffusion transformers~\cite{peebles2023dit,wan2025wan} trained with flow matching~\cite{lipman2023flow,liu2023rectified}.
Related video world models synthesize long-horizon manipulation videos with physical alignment~\cite{zhang2025mindv}, optimize policies inside 4D embodied simulators~\cite{zhang2026robostereo}, control multiple agents through heterogeneous action interfaces~\cite{wang2026liveact}, or transfer egocentric actions for world simulation~\cite{ma2026egoact}.
LingBot-VA~\cite{li2026lingbotva} predicts future video autoregressively across the episode and infers actions from it, whereas Fast-WAM~\cite{yuan2026fastwam} couples a video expert and an action expert in a mixture-of-transformers (MoT) over a local prediction window, either denoising future video and actions jointly (Fast-WAM-J) or skipping test-time video synthesis.
Because both variants condition only on the current observation, they remain memory-free; \modelname builds on the joint MoT architecture of Fast-WAM-J and adds a bounded episodic memory read by a dedicated expert.

\noindent\textbf{Memory for robot policies.}
SAM2Act~\cite{fang2025sam2act} integrates a memory architecture inspired by video segmentation models into manipulation, MemoryVLA~\cite{shi2025memoryvla} maintains a perceptual-cognitive memory bank from which a VLA retrieves, and Mem-0~\cite{chen2026rmbench} separates a planning module from an execution module with a subtask-end classifier.
Within WAMs, LingBot-VA~\cite{li2026lingbotva} keeps the KV history of past frames and actions, MemoryWAM~\cite{yang2026memorywam} combines recent, anchor, and compressed gist memories in the video backbone's cache, much like segment-level recurrence and memory tokens in sequence models~\cite{dai2019transformerxl,bulatov2022rmt}, InternW0-$\Delta$~\cite{miao2026internw0delta} conditions the video backbone on the first frame and a recent frame, and DiM-WAM~\cite{wang2026dimwam} adds banks of merged event tokens, each with an initial-state anchor and the latest event, to LingBot-VA.
WorldBridge~\cite{cen2026worldbridge} gives the video backbone short- and long-term visual memory, and HiMem-WAM~\cite{sun2026himemwam} writes compact task states to a memory bank at predicted skill boundaries.
Among VLAs, EventVLA~\cite{yang2026eventvla} stores keyframes selected at task events.
Temporal context has also been shown to matter for dynamic manipulation~\cite{feng2026tempo}, and conditioning on past decisions improves consistency across action chunks~\cite{liu2024bid}.
\modelname retains full-resolution anchor frames and compressed intermediate keyframes, but routes them through a dedicated memory expert rather than the video backbone, isolating current-window video modeling from bounded visual--textual history.

\section{Method}
\label{sec:method}

\subsection{Motivation and Overview}
\label{sec:prelim}

At replanning time $t_k=kH_e$, a robot policy receives a multi-view RGB observation $o_{t_k}$, proprioceptive state $q_{t_k}$, and instruction $\ell$, predicts an action chunk $a_{t_k:t_k+H}$, and executes its first $H_e$ actions.
We use a head camera and two wrist cameras, with $H{=}32$ and $H_e{=}24$ at 15\,Hz, giving a replanning interval of 1.6\,s.
The current observation alone can leave task progress ambiguous: in \task{Swap-Blocks}, the scene after a completed swap looks like the initial scene, although the required next action differs.
The policy must therefore condition its decision on earlier observations.

This setting raises two design questions: what history should be retained, and how should it be encoded alongside the current observation?
Because recalling initial object placements demands spatial detail while tracking completed actions requires observations spread over time, historical inputs differ from the contiguous, full-resolution window processed by a video model, motivating a dedicated encoder that adapts its parameters to historical memory.

\modelname assigns this role to \memdit, a dedicated expert that conditions joint video--action prediction (\cref{fig:overview}).
We build on Fast-WAM-J, the joint video--action denoising variant of Fast-WAM~\cite{yuan2026fastwam}, whose \videodit and \actiondit form a mixture-of-transformers~\cite{liang2024mot} with separate parameters and shared attention.
The three camera views are arranged in a fixed mosaic and encoded by the Wan2.2 VAE; \videodit processes the clean current latent frame and eight noisy future latent frames (120 patch tokens per latent frame), \actiondit processes noisy actions, and \memdit reads the past.
History reaches both the video and action streams through shared attention to \memdit's features, allowing predicted future frames and motor commands to be denoised jointly under historical context.
We next define the memory representation (\cref{sec:memory}), its integration into the model (\cref{sec:memdit}), and training and execution (\cref{sec:train_infer}).

\subsection{Bounded Multimodal Memory}
\label{sec:memory}

\begin{figure*}[t]
  \centering
  \includegraphics[width=0.96\textwidth]{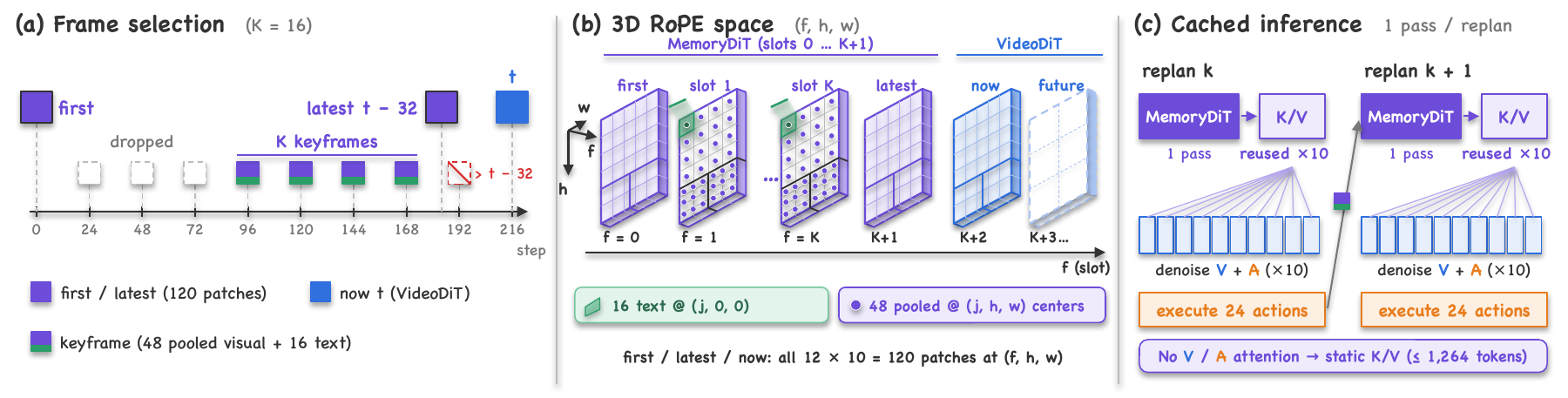}
    \vspace{-1.0em}
  \caption{\textbf{Bounded multimodal memory and single-pass cached inference.}
  (a)~Full-resolution first ($t{=}0$) and latest ($t{-}32$) anchor frames are paired with up to $K$ earlier replanning keyframes compressed into 48 pooled visual and 16 text tokens.
  (b)~Slot-indexed 3D RoPE indexes temporal slots ($f{=}0,\dots,K{+}1$) rather than elapsed control steps, placing pooled tokens at their cell centers and descriptors at $(j,0,0)$.
  (c)~At each replanning step, \memdit runs once and cached keys and values are reused across all video--action denoising passes.}
    \vspace{-1.5em}
  \label{fig:memory}
\end{figure*}

\noindent\textbf{Frame selection.}
We retain the initial scene and a bounded record of subsequent progress (\cref{fig:memory}a).
The first observation $o_0$ persists throughout the episode, while a reference observation $o_{t-H}$ provides a recent historical state one action horizon before the current observation.
The reference slot is hidden when $t<H$.
For intermediate history, we select the $K$ most recent replanning times $t_j$ satisfying $0<t_j\leq t-H$, in chronological order.
Writing $F$ for full-resolution visual tokenization and $C$ for compressed visual--textual tokenization, the memory is
\begin{equation}
  \begin{aligned}
  M_t &= [\,F(o_0)\mid \mathcal C_t\mid F(o_{t-H})\,],\\
  \mathcal C_t &= [\,C(o_{t_1},c_1)\mid\cdots\mid C(o_{t_m},c_m)\,],
  \end{aligned}
  \label{eq:memory}
\end{equation}
where $m\leq K$ and $c_j$ is the descriptor associated with keyframe $t_j$.
Unused slots and an unavailable reference frame are masked.

\noindent\textbf{Visual--textual tokenization.}
Every observation is encoded by the VAE independently, preventing its causal temporal convolutions from mixing distinct memory times.
The first and reference frames each retain 120 patch tokens on a $12\times10$ grid.
Intermediate keyframes are pooled separately within each camera region: the head view occupies the top two thirds of the mosaic, and the wrist views share the bottom third.
A $4\times4$ pooling grid per camera yields 48 visual tokens; linear patch embedding makes this equivalent to embedding the corresponding region-averaged latents.
Each keyframe also has a 16-token descriptor encoded by the frozen T5 encoder~\cite{raffel2020t5} and projected through MemoryDiT's text embedding.
A VLM produces concise state descriptors from the keyframe views and task instruction, offline for training and online at test time.
The token budget is
\begin{equation}
  \begin{aligned}
  N_{\mathrm{mem}} &\leq 2N_{\mathrm{full}} + K(N_{\mathrm{pool}}+N_{\mathrm{text}})\\
  &= 240 + 64K.
  \end{aligned}
  \label{eq:memory_budget}
\end{equation}
Thus $K{=}16$ bounds the memory at 1,264 tokens, while the first frame remains available regardless of episode length.

\noindent\textbf{Slot-indexed 3D RoPE.}
Memory tokens use the video expert's 3D RoPE~\cite{su2024roformer}, with temporal coordinates assigned to memory slots rather than elapsed control steps (\cref{fig:memory}b).
The first frame occupies $f{=}0$, the $m$ selected keyframes are right-aligned at $f{=}K{-}m{+}1,\dots,K$, and the reference frame occupies $f{=}K{+}1$; the current and future video frames follow at $K{+}2,K{+}3,\dots$ (shared by the in-backbone baselines).
Full-resolution tokens use their patch coordinates, pooled tokens use their cell centers, and descriptor tokens (with word order encoded by T5) share $(j,0,0)$ to align with slot $j$ in time.
Slot indexing preserves chronological order while bounding the positional range as the episode grows, shifting older keyframes down one slot as new ones enter.

\subsection{Memory-Decoupled World Action Modeling}
\label{sec:memdit}
\label{sec:topology}

\noindent\textbf{Dedicated memory expert.}
MemoryDiT provides a separate set of parameters for encoding historical inputs while retaining the representation learned by the video backbone.
VideoDiT is the Wan2.2-5B diffusion transformer~\cite{wan2025wan}, and ActionDiT is a 1B transformer with matching depth and attention geometry.
MemoryDiT copies VideoDiT's architecture and weights, including its patch and text embeddings, but omits the output head.
Its diffusion timestep is fixed to $\tau{=}0$ because memory is never noised.
It retains its own projections, feed-forward layers, and cross-attention, allowing adaptation to pooled visual tokens and descriptors without sharing these parameters with VideoDiT.
As in Fast-WAM-J, the experts cross-attend to the T5 instruction embedding with the proprioceptive state appended.

\noindent\textbf{Joint attention.}
The three experts exchange information through one masked attention operation per layer.
For expert $e\in\{M,V,A\}$, let $Q_e,K_e,U_e$ denote its independently projected queries, keys, and values, with RoPE applied to queries and keys (action tokens indexed at $0,\dots,H{-}1$).
Concatenating keys and values across experts gives $\bar K=[K_M;K_V;K_A]$ and $\bar U=[U_M;U_V;U_A]$.
The attention output for expert $e$ is
\begin{equation}
  O_e = \operatorname{softmax}\!\left(
  \frac{Q_e\bar K^{\mathsf T}}{\sqrt{d}}+B_e
  \right)\bar U,
  \label{eq:joint_attention}
\end{equation}
where $d$ is the attention head dimension and $B_e$ is the corresponding row block of the attention mask.
The output then passes through the expert's own subsequent layers.
Within memory, slot $i$ attends to valid slots $0,\dots,i$, and visual and text tokens within a slot attend to one another.
Memory never attends to video or action tokens.
Video tokens read all valid memory tokens in addition to their Fast-WAM-J video context; action tokens read memory, current and future video, and all action tokens (\cref{fig:overview}b).
Invalid memory slots are masked for every query.

\noindent\textbf{Reusable memory conditioning.}
The attention mask makes memory features independent of the evolving video and action noise.
For fixed conditioning within a replanning step, MemoryDiT's layerwise keys and values therefore remain unchanged across denoising iterations.
We compute them once and reuse them for all 10 joint video--action denoising steps, recomputing them at the next replanning time (\cref{fig:memory}c).
Unlike diffusion feature caching~\cite{liu2025cachesurvey,zheng2025clusca,zheng2026foca,liu2026linca}, including its use in video world models~\cite{song2025hero}, which approximates features of noisy tokens across nearby timesteps, this reuse is exact because memory features do not depend on the denoising state.
Moving historical tokens into MemoryDiT keeps VideoDiT's own token sequence fixed to the current prediction window while decoupling memory encoding from the iterative denoising loop.

\subsection{Training and Inference}
\label{sec:train_infer}

\noindent\textbf{Training objective.}
We jointly train video and action prediction with flow matching~\cite{lipman2023flow,liu2023rectified}.
For $s\in\{\mathrm{act},\mathrm{vid}\}$, let $x_s$ denote the clean action chunk or future video latents and construct $x_s^\tau=(1-\tau)x_s+\tau\epsilon_s$, where $\epsilon_s\sim\mathcal{N}(0,I)$.
The objective is
\begin{equation}
  \begin{aligned}
  \mathcal L &= \lambda_a\mathcal L_{\mathrm{act}}+\lambda_v\mathcal L_{\mathrm{vid}},\\
  \mathcal L_s &= \mathbb E_{\tau,\epsilon_s}
  \big\|v_{\theta,s}(x_s^\tau,\tau)-(\epsilon_s-x_s)\big\|_2^2,
  \end{aligned}
  \label{eq:loss}
\end{equation}
with the conditioning inputs and attention dependencies of \cref{sec:memdit} omitted for brevity.
The current video latent and memory remain clean, with $\lambda_a{=}\lambda_v{=}1$.

\noindent\textbf{End-to-end fine-tuning.}
We fine-tune all three experts jointly using memory constructed from the historical observations eligible during a rollout.
For a window starting at time $t$, we take the episode's first frame, the reference frame at $t-H$ when available, and keyframes on the replanning grid $\{0,H_e,2H_e,\dots\}$, using the selection, encoding, and masking rules of \cref{sec:memory}.
The training schedule and optimization hyperparameters are reported in \cref{sec:exp_setup}.

\noindent\textbf{Online execution.}
Each episode starts with an empty history, after which the first observation is retained.
At each replanning step, the policy encodes the current observation, assembles eligible historical frames and descriptors, computes MemoryDiT's keys and values once, and jointly denoises the future video and 32-action chunk in 10 steps before executing the first 24 actions.
The current keyframe is committed to history after chunk prediction and becomes readable under the same eligibility rule used in training ($t_j \le t - H$, i.e., after $\lceil H/H_e\rceil{=}2$ replanning intervals or $2H_e{=}48$ steps), allowing online VLM captioning of $o_{t_k}$ to run asynchronously during robot execution (\cref{sec:exp_efficiency}) while retaining $o_{t-H}$ for reference slots.

\section{Experiments}
\label{sec:exp}

We evaluate \modelname along four axes: manipulation success across all nine RMBench tasks, the contribution of its memory architecture and multimodal representation, the computational scaling of history conditioning, and real-robot deployment.

\subsection{Experimental Setup}
\label{sec:exp_setup}

\noindent\textbf{Benchmark, protocol, and metrics.}
We use RMBench~\cite{chen2026rmbench}, a memory-dependent manipulation benchmark on RoboTwin~2.0~\cite{chen2025robotwin2} with a bimanual ALOHA-AgileX robot (14-D joint control, three RGB cameras), comprising five single-item $M(1)$ and four multi-item $M(n)$ tasks with 50 demonstrations per task (\cref{tab:main}).
We train a single multi-task policy across all nine tasks and evaluate over 100 trials per task (900 total) in the clean setting with seen instructions (250--1,500 step limits), reporting per-task success rates and macro-averages over $M(1)$, $M(n)$, and all nine tasks.

\noindent\textbf{Implementation details.}
\modelname uses $K{=}16$ compressed keyframes and updates all three experts with AdamW on eight GPUs (5\% linear warm-up, cosine decay, 20 epochs).
Descriptors are generated by a VLM offline for training and online at test time; full hyperparameters are in the supplement.

\subsection{Comparison with Baselines}
\label{sec:exp_main}

\begin{table*}[t]
  \centering
  \caption{\textbf{Results on RMBench.}
  Success rates with 50 demonstrations per task; tasks are grouped by memory complexity into single-item $M(1)$ and multi-item $M(n)$ as in RMBench.
  All averages are task macro-averages: Avg.\ over each group and Avg-9 over all nine tasks.
  Upper block: one policy per task (single), excerpted from the official RMBench benchmark~\cite{chen2026rmbench}$^{\dagger}$ and~\cite{sun2026himemwam}.
  Lower block: multi-task policies co-trained across all nine tasks (co-train) and evaluated under a shared protocol.
  Mem.: the policy conditions on observations beyond its recent window. Bold: best; underlined: second best.
}
  \label{tab:main}
  \small
  \setlength{\tabcolsep}{3.0pt}
  \begin{adjustbox}{max width=\textwidth}
  \begin{tabular}{lcc cccccc ccccc c}
    \toprule
    & & & \multicolumn{6}{c}{$M(1)$} & \multicolumn{5}{c}{$M(n)$} & \\
    \cmidrule(lr){4-9}\cmidrule(lr){10-14}
    Method & Mem. & Training & Observe & Rearr. & Put-back & Swap-B & Swap-T & Avg. & Battery & Ranking & Cover & Press & Avg. & Avg-9 \\
    \midrule
    DP~\cite{chi2023diffusionpolicy}$^{\dagger}$ & \xmark & single & 1\% & 0\% & 0\% & 11\% & 20\% & 6.4\% & 10\% & 10\% & 0\% & 0\% & 5.0\% & 5.8\% \\
    ACT~\cite{zhao2023act}$^{\dagger}$ & \xmark & single & 1\% & 29\% & 0\% & 2\% & 2\% & 6.8\% & 19\% & 0\% & 0\% & 0\% & 4.8\% & 5.9\% \\
    $\pi_{0.5}$~\cite{pi2025pi05}$^{\dagger}$ & \xmark & single & 9\% & 13\% & 11\% & 24\% & 15\% & 14.4\% & 16\% & 6\% & 0\% & 0\% & 5.5\% & 10.4\% \\
    X-VLA~\cite{zheng2025xvla}$^{\dagger}$ & \xmark & single & 9\% & 13\% & 18\% & 16\% & 3\% & 11.8\% & 26\% & 1\% & 2\% & 0\% & 7.3\% & 9.8\% \\
    MemoryVLA~\cite{shi2025memoryvla}$^{\dagger}$ & \cmark & single & 0\% & 22\% & 50\% & 17\% & 9\% & 19.6\% & 25\% & 12\% & 40\% & 0\% & 19.3\% & 19.4\% \\
    Mem-0~\cite{chen2026rmbench}$^{\dagger}$ & \cmark & single & 4\% & \underline{89\%} & \underline{90\%} & \underline{67\%} & 14\% & \underline{52.8\%} & 28\% & 18\% & \underline{68\%} & 0\% & \underline{28.5\%} & \underline{42.0\%} \\
    HiMem-WAM~\cite{sun2026himemwam} & \cmark & single & \underline{28\%} & 33\% & 32\% & 38\% & 27\% & 31.6\% & 28\% & 24\% & 19\% & \underline{8\%} & 19.8\% & 26.3\% \\
    \midrule
    Fast-WAM-J~\cite{yuan2026fastwam} & \xmark & co-train & 14\% & 16\% & 0\% & 0\% & 12\% & 8.4\% & \underline{30\%} & 0\% & 0\% & 0\% & 7.5\% & 8.0\% \\
    LingBot-VA~\cite{li2026lingbotva} & \cmark & co-train & 16\% & 33\% & 16\% & 15\% & \underline{78\%} & 31.6\% & 15\% & \underline{31\%} & 0\% & \textbf{20\%} & 16.5\% & 24.9\% \\
    \rowcolor{mygray2}
    \modelname (ours) & \cmark & co-train & \textbf{47\%} & \textbf{100\%} & \textbf{100\%} & \textbf{88\%} & \textbf{100\%} & \textbf{87.0\%} & \textbf{37\%} & \textbf{79\%} & \textbf{99\%} & 3\% & \textbf{54.5\%} & \textbf{72.6\%} \\
    \bottomrule
  \end{tabular}
  \end{adjustbox}
  \vspace{-1.0em}
\end{table*}

\begin{figure}[t]
  \centering
  \includegraphics[width=\linewidth]{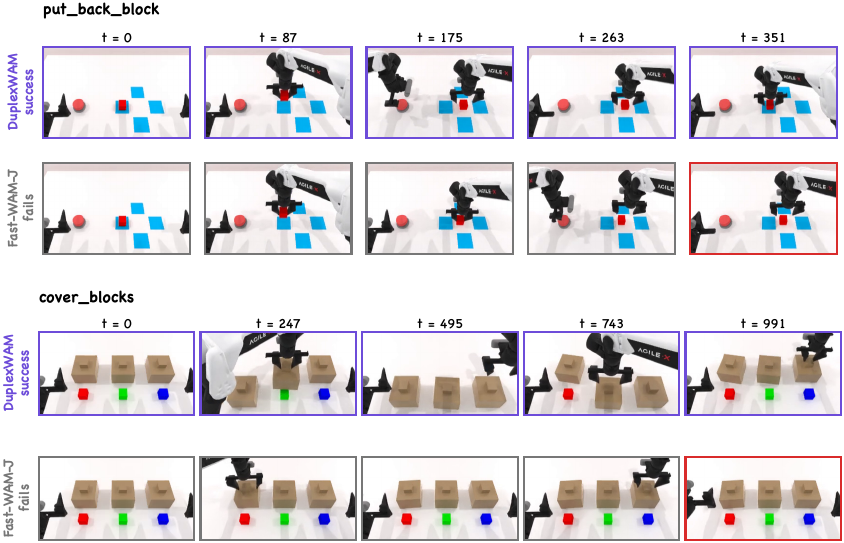}
  \caption{\textbf{Qualitative comparison on matched initial states.}
  \modelname (purple) and memory-free Fast-WAM-J (gray) at matched steps; the last column is \modelname's completion step, and red frames mark the failing rollout.
  In \task{Put-Back-Block}, \modelname returns the block to its starting mat; in \task{Cover-Blocks}, it completes the sequence after boxes hide the block colors.}
  \label{fig:qualitative}
    \vspace{-1.8em}
\end{figure}

\noindent\textbf{Quantitative comparison.}
\cref{tab:main} compares \modelname with published single-task policies (upper block) and nine-task co-trained policies (lower block) under the standard RMBench protocol.
The single-task block compiles the official RMBench baselines~\cite{chen2026rmbench} (DP~\cite{chi2023diffusionpolicy}, ACT~\cite{zhao2023act}, $\pi_{0.5}$~\cite{pi2025pi05}, X-VLA~\cite{zheng2025xvla}, MemoryVLA~\cite{shi2025memoryvla}, Mem-0) alongside HiMem-WAM~\cite{sun2026himemwam}.
For multi-task evaluation, because concurrent in-backbone memory WAMs~\cite{yang2026memorywam,miao2026internw0delta,wang2026dimwam,cen2026worldbridge} do not release code or checkpoints (or use modified protocols), we evaluate our memory-free Fast-WAM-J~\cite{yuan2026fastwam} backbone under the same nine-task full fine-tuning recipe, co-train the open-source memory WAM LingBot-VA~\cite{li2026lingbotva} across all nine tasks from its released RoboTwin checkpoint using its official recipe, and construct controlled in-backbone concatenation WAM baselines in \cref{sec:exp_ablation}.
A single nine-task \modelname policy reaches 72.6\% Avg-9, outperforming the strongest official baseline Mem-0 (42.0\%) by 30.6 percentage points, co-trained LingBot-VA (24.9\%) by 47.7 points, and memory-free Fast-WAM-J (8.0\%) by 64.6 points, ranking first on eight of the nine tasks.
On single-item tasks $M(1)$, its 87.0\% average exceeds Mem-0 (52.8\%), reaching 100\% on \task{Rearrange-Blocks}, \task{Put-Back-Block}, and \task{Swap-T}, and 88\% on \task{Swap-Blocks}.
On multi-item tasks $M(n)$, it averages 54.5\% vs.\ 28.5\% for Mem-0 and 16.5\% for LingBot-VA, reaching 99\% on \task{Cover-Blocks} and 79\% on \task{Blocks-Ranking-Try} (trailing only on \task{Press-Button}, where transient presses can fall between fixed 24-step keyframe intervals).
Memory-free policies—including nine-task Fast-WAM-J (8.0\% Avg-9, with 0\% on \task{Put-Back-Block}, \task{Swap-Blocks}, \task{Blocks-Ranking-Try}, \task{Cover-Blocks}, and \task{Press-Button})—stay at or below 10.4\% Avg-9, confirming that RMBench cannot be solved from the current observation alone.

\noindent\textbf{Qualitative comparison.}
\cref{fig:teaser,fig:qualitative} compare rollouts of \modelname and memory-free Fast-WAM-J from matched initial states.
In simulated \task{Observe-and-Pickup} (\cref{fig:teaser}, center bottom), \modelname recalls the occluded target box after the wall rises, whereas Fast-WAM-J grasps a distractor.
In \task{Put-Back-Block} (\cref{fig:qualitative}, top), both policies move the block to the center and press the button, but only \modelname returns it to its starting mat.
In \task{Cover-Blocks} (bottom), Fast-WAM-J repeatedly lifts and replaces boxes once the colors are hidden, whereas \modelname completes the sequence from earlier visual evidence.

\subsection{Ablation Studies}
\label{sec:exp_ablation}
\label{sec:exp_memdit}
\label{sec:exp_content}

\begin{table}[t]
  \centering
  \caption{\textbf{Memory placement and conditioning ablations.} Evaluated across all nine RMBench tasks; Avg-9 is the nine-task macro-average and Swap-B is \task{Swap-Blocks}.
  In-backbone concatenation and \modelname variants are nine-task co-trained policies sharing the same full fine-tuning recipe.}
  \label{tab:ablation_memdit}
  \small
  \setlength{\tabcolsep}{4.5pt}
  \begin{adjustbox}{max width=\linewidth}
  \begin{tabular}{lccc}
    \toprule
    Variant & Memory input & Swap-B & Avg-9$\uparrow$ \\
    \midrule
    Fast-WAM-J~\cite{yuan2026fastwam} (no memory) & None & 0\% & 8.0\% \\
    \midrule
    Fast-WAM-J + frame concat & 2 anchors ($K{=}0$) & 26\% & 57.4\% \\
    Fast-WAM-J + heterog.\ concat & Anchors + $K{=}16$ & 45\% & 43.0\% \\
    \midrule
    \modelname w/o keyframes & 2 anchors ($K{=}0$) & 71\% & 61.0\% \\
    \rowcolor{mygray2}
    \modelname (ours) & Anchors + $K{=}16$ & \textbf{88\%} & \textbf{72.6\%} \\
    \quad Memory masked at test time & Masked & 0\% & 0.0\% \\
    \bottomrule
  \end{tabular}
  \end{adjustbox}
  \vspace{-1.0em}
\end{table}

\begin{table}[t]
  \centering
  \caption{\textbf{Memory components and representations.} Nine-task macro-averages (Avg-9) and representative task success rates for nine-task co-trained policies.}
  \label{tab:ablation_content}
  \small
  \setlength{\tabcolsep}{5pt}
  \begin{adjustbox}{max width=\linewidth}
  \begin{tabular}{lccc}
    \toprule
    Variant & Put-back & Swap-B & Avg-9$\uparrow$ \\
    \midrule
    \rowcolor{mygray2}
    \modelname (ours) & \textbf{100\%} & \textbf{88\%} & \textbf{72.6\%} \\
    \midrule
    \quad w/o keyframes ($K{=}0$) & \textbf{100\%} & 71\% & 61.0\% \\
    \quad Template descriptors at test time & \textbf{100\%} & 80\% & 64.0\% \\
    \quad w/o first frame at test time & 22\% & 0\% & 26.2\% \\
    \bottomrule
  \end{tabular}
  \end{adjustbox}
  \vspace{-1.0em}
\end{table}

\begin{figure}[t]
  \centering
  \includegraphics[width=\linewidth]{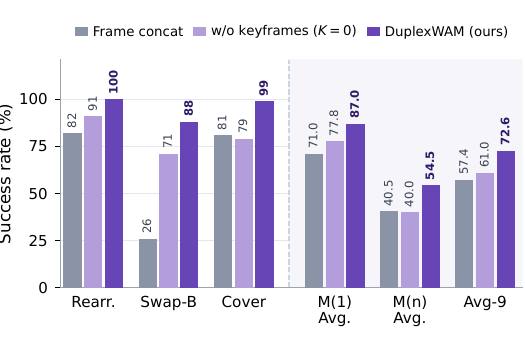}
  \vspace{-1em}
  \caption{\textbf{Controlled nine-task architecture and keyframe ablations.}
  Under an identical full fine-tuning recipe, \modelname ($K{=}16$) outperforms in-backbone frame concatenation across both single-item $M(1)$ (87.0\% vs.\ 71.0\% Avg.) and multi-item $M(n)$ tasks (54.5\% vs.\ 40.5\% Avg.; 72.6\% vs.\ 57.4\% Avg-9).
  Removing intermediate keyframes (w/o keyframes, $K{=}0$) isolates a matched two-frame input, under which routing anchors through \memdit still surpasses in-backbone concatenation (61.0\% vs.\ 57.4\% Avg-9; 71\% vs.\ 26\% on \task{Swap-Blocks}).}
  \label{fig:results}
  \vspace{-1.5em}
\end{figure}

\noindent\textbf{Memory placement and expert design.}
To separate memory architecture from training recipes and memory content, we compare routing history through \memdit against concatenating the same historical tokens inside \videodit under two matched input settings (\cref{tab:ablation_memdit,fig:results}; per-task results in the supplement):
(1)~\emph{Matched two-frame anchors ($K{=}0$, 240 tokens):} Even with two homogeneous full-resolution anchor frames, decoupling them into \memdit outperforms concatenating them inside \videodit (61.0\% vs.\ 57.4\% Avg-9), lifting \task{Swap-Blocks} from 26\% to 71\% while multi-item $M(n)$ tasks remain limited by missing intermediate states under both designs.
(2)~\emph{Matched heterogeneous memory ($K{=}16$, 1,264 tokens):} Appending the full multimodal memory directly to \videodit lowers Avg-9 from 57.4\% to 43.0\% and drops the $M(n)$ average from 40.5\% to 15.5\%, confirming that weights pretrained for contiguous, noisy video windows struggle to jointly encode clean ($\tau{=}0$), pooled, and textual history.
Routing the same heterogeneous memory through \memdit instead reaches 72.6\% Avg-9 and 88\% on \task{Swap-Blocks} in a single cached pass, outperforming in-backbone heterogeneous concatenation by 29.6 percentage points.
Masking memory at test time reduces success to 0.0\%, ruling out current-frame shortcuts.

\noindent\textbf{Memory components and division of labor.}
Starting from the full \modelname policy (72.6\% Avg-9), \cref{tab:ablation_content,fig:heterogeneity}c ablate each component of the multimodal memory defined in \cref{sec:memory}:
(1)~\emph{Intermediate keyframes track multi-step progress:} Removing the $K{=}16$ compressed keyframes (\emph{w/o keyframes}, $K{=}0$) preserves 100\% success on \task{Put-Back-Block}, where the initial layout alone specifies the goal, but drops Avg-9 by 11.6 percentage points from 72.6\% to 61.0\%, reducing \task{Swap-Blocks} from 88\% to 71\%, \task{Cover-Blocks} from 99\% to 79\%, and \task{Blocks-Ranking-Try} from 79\% to 42\%, where intermediate progress must be retained.
(2)~\emph{Full-resolution first frame anchors initial goals:} Removing the first frame at test time causes Avg-9 to drop sharply from 72.6\% to 26.2\%, with \task{Cover-Blocks} dropping from 99\% to 35\%, \task{Put-Back-Block} from 100\% to 22\%, and \task{Swap-Blocks} from 88\% to 0\%, confirming that fine spatial detail from $t{=}0$ is indispensable for recalling disappearing targets.
(3)~\emph{Semantic VLM descriptors complement visual tokens without creating text shortcuts:} Replacing VLM-generated keyframe captions at test time with a fixed, uninformative template string lowers Avg-9 by 8.6 percentage points from 72.6\% to 64.0\% and reduces \task{Swap-Blocks} from 88\% to 80\%, while still outperforming the anchor-only variant without keyframes (61.0\% Avg-9 and 71\% on \task{Swap-Blocks}) by 3.0 points.
This confirms both that informative semantic descriptions substantially sharpen multi-step progress tracking under severe perceptual aliasing and that the 48 pooled visual tokens per keyframe provide a self-sufficient visual foundation without degenerating into a text shortcut.

\subsection{Efficiency and Memory Scaling}
\label{sec:exp_efficiency}

\begin{table}[t]
  \centering
  \caption{\textbf{Memory scaling and per-replan inference cost.}
  Allocated memory tokens, forward passes per replanning step (M: MemoryDiT; V+A: VideoDiT and ActionDiT), and median wall-clock replanning latency on a single GPU.}
  \label{tab:efficiency}
  \small
  \setlength{\tabcolsep}{4.0pt}
  \begin{adjustbox}{max width=\linewidth}
  \begin{tabular}{lccc}
    \toprule
    Method & Memory tokens & Forward passes & Latency \\
    \midrule
    Fast-WAM-J (no memory) & 0 & 10 V+A & 1.03\,s \\
    Fast-WAM-J + frame concat ($K{=}0$) & 240 & 10 V+A & 1.03\,s \\
    Fast-WAM-J + heterog.\ concat ($K{=}16$) & 1,264 & 10 V+A & 1.68\,s \\
    \midrule
    \modelname w/o keyframes ($K{=}0$) & 240 & 1 M + 10 V+A & 1.08\,s \\
    \rowcolor{mygray2}
    \modelname (ours, $K{=}16$) & 1,264 & 1 M + 10 V+A & 1.18\,s \\
    \midrule
    LingBot-VA~\cite{li2026lingbotva} & $\mathcal{O}(n)$ & 25 V + 50 A & $\mathcal{O}(n)$ \\
    \bottomrule
  \end{tabular}
  \end{adjustbox}
  \vspace{-1.0em}
\end{table}

\begin{table}[t]
  \centering
  \caption{\textbf{Real-robot evaluation on AgileX Piper.} Successes over 20 trials per task (\cref{fig:real_setup}); all policies are fine-tuned on the same 21 demonstrations per task.}
  \label{tab:real}
  \small
  \setlength{\tabcolsep}{5.5pt}
  \begin{adjustbox}{max width=\linewidth}
  \begin{tabular}{lccc>{\columncolor{mygray2}}c}
    \toprule
    Task & $\pi_{0.5}$~\cite{pi2025pi05} & Fast-WAM-J~\cite{yuan2026fastwam} & \modelname & Rate \\
    \midrule
    \task{Put-Back-Block} & 3/20 (15\%) & 4/20 (20\%) & \textbf{18/20} & \textbf{90.0\%} \\
    \task{Swap-Blocks}    & 1/20 (5\%)  & 2/20 (10\%) & \textbf{16/20} & \textbf{80.0\%} \\
    \midrule
    Total                 & 4/40 (10.0\%) & 6/40 (15.0\%) & \textbf{34/40} & \textbf{85.0\%} \\
    \bottomrule
  \end{tabular}
  \end{adjustbox}
  \vspace{-1em}
\end{table}

\cref{tab:efficiency} summarizes the computational structure, scaling, and measured wall-clock latency of memory conditioning on a single GPU.
Unlike autoregressive caches that grow as $\mathcal{O}(n)$ and require 25 video and 50 action passes per chunk, \modelname pre-allocates a fixed-size memory tensor of 1,264 tokens ($K{=}16$, masking unfilled slots), keeping per-replan latency invariant to episode length.
While two anchor frames (240 tokens) add minimal cost inside \videodit at $K{=}0$ (1.03\,s vs.\ 1.08\,s for \memdit), concatenating the full 1,264-token heterogeneous memory ($K{=}16$) into \videodit doubles its sequence across all 10 denoising passes and raises latency to 1.68\,s.
Because \memdit runs once per replanning step and caches its keys and values across the 10 denoising passes, full \modelname takes 1.18\,s (500\,ms faster than heterogeneous concatenation and only 150\,ms above memory-free Fast-WAM-J).
Moreover, because each keyframe $o_{t_k}$ only becomes eligible once $t_k \le t - H$ (two replanning intervals after capture), VLM captioning (median 1.57\,s) runs asynchronously during action execution without blocking denoising.

\subsection{Real-Robot Evaluation}
\label{sec:exp_real}

\begin{figure}[t]
  \centering
  \includegraphics[width=\linewidth]{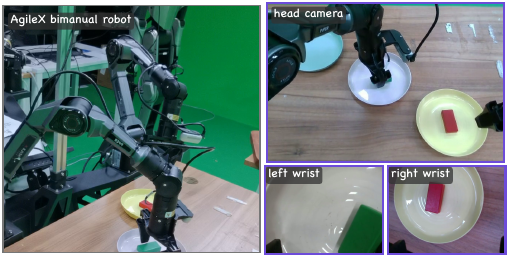}
  \vspace{-1.5em}
  \caption{\textbf{Real-robot platform and camera views.}
  A 14-DoF AgileX Piper bimanual robot (left) with a head camera and two wrist cameras (right), matching the RMBench camera layout.}
  \label{fig:real_setup}
  \vspace{-1em}
\end{figure}

We deploy \modelname on a 14-DoF bimanual AgileX Piper robot with a head camera and two wrist cameras matching the RMBench layout (\cref{fig:real_setup}), evaluating on real-world \task{Put-Back-Block} (moving a block from one of three colored plates to the center and returning it to its starting plate) and \task{Swap-Blocks} (exchanging two blocks via the empty buffer plate; \cref{fig:teaser}, center top).
For each task, we collect 21 teleoperated demonstrations at 30\,Hz and fine-tune our nine-task RMBench checkpoint, comparing against $\pi_{0.5}$~\cite{pi2025pi05} and memory-free Fast-WAM-J~\cite{yuan2026fastwam} fine-tuned on the same demonstrations over 20 trials per task (full rollouts across all initial layouts in the supplement).
As shown in \cref{tab:real}, once the block is at the center in \task{Put-Back-Block} or on the buffer plate in \task{Swap-Blocks}, the current view no longer reveals the starting plate or prior moves: memory-free policies default to guessing or looping (10.0\% for $\pi_{0.5}$ and 15.0\% for Fast-WAM-J), whereas \modelname succeeds in 18/20 and 16/20 trials, reaching 85.0\% overall.

\section{Conclusion}
\label{sec:conclusion}

We presented \modelname, a world action model in which memory has its own expert: \videodit sees only the current window, and \memdit, initialized from \videodit but with its own weights, reads a bounded, multimodal memory of full-resolution first and latest frames and keyframes compressed into pooled visual tokens and short descriptors, computed once per replanning step.
A single policy co-trained on all nine tasks of RMBench achieves an Avg-9 of 72.6\%, and reaches 85.0\% success in real-robot deployment on a bimanual AgileX Piper platform.
Controlled nine-task ablations confirm that routing history through a dedicated memory expert substantially outperforms in-backbone concatenation under both two-frame anchors (61.0\% vs.\ 57.4\% Avg-9) and full heterogeneous memory (72.6\% vs.\ 43.0\% Avg-9), while full-resolution anchors, pooled visual keyframes, and semantic state descriptors fulfill complementary roles across long-horizon tasks.

\clearpage
\section*{LLM Usage Statement}
Large language models (OpenAI Codex, Claude, and Gemini) were used strictly at the assist level to edit and refine author-produced content across the manuscript text, research claims and conclusions, code and implementation, experiment execution and result analysis, data processing and annotation workflows, and figure generation scripts, as well as LaTeX formatting and compilation. No LLMs or AI tools were used for related work and citations, or to obtain reviewer-style feedback on the manuscript. The authors take full responsibility for all submitted content, including the accuracy, reproducibility, and integrity of all code, data, results, and citations.

{
    \small
    \bibliographystyle{ieeenat_fullname}
    \bibliography{main}
}

\clearpage
\setcounter{page}{1}
\maketitlesupplementary

\tableofcontents
\setcounter{page}{1}
\renewcommand{\thepage}{S\arabic{page}}
\renewcommand{\thetable}{S\arabic{table}}
\renewcommand{\thefigure}{S\arabic{figure}}
\setcounter{section}{0}
\setcounter{figure}{0}
\setcounter{table}{0}

\appendix

\section{Additional Related Work}
\label{sec:supp_related}

\noindent\textbf{Memory in long video generation and mixtures of experts.}
Long video generators face the same trade-off between context length and cost.
FramePack~\cite{zhang2025framepack} packs past frames into a fixed-length context according to their importance, Long Context Tuning~\cite{guo2025lct} extends attention across the shots of a scene, and Context-as-Memory~\cite{yu2025contextasmemory} and WorldMem~\cite{xiao2025worldmem} retrieve relevant past frames from a memory bank.
Memory Forcing~\cite{zhang2026memoryforcing} splits a fixed-size KV cache into sink, archive, and working banks so that intermediate events stay attendable during streaming generation, SubjectAnchor~\cite{wang2026subjectanchor} conditions each shot of a multi-shot story on subject keyframes retrieved from earlier shots, and a controlled study~\cite{chen2026vmembench} finds that retrieved visual memory improves recall of past entities but can lower precision and reinforce outdated appearances.
These methods condition one video backbone on its own past frames, typically with rotary positions~\cite{su2024roformer,wei2025videorope} that place past and present on a shared timeline; Memory Forcing and SubjectAnchor instead reassign temporal indices per memory bank or subject.
\modelname likewise indexes memory by bounded slot order rather than elapsed frame time, but routes it through a dedicated expert.
Mixture-of-transformers~\cite{liang2024mot} instead decouples the weights of different modalities while letting all tokens meet in one self-attention, and Fast-WAM uses it to separate video from actions.
\modelname applies the same decoupling along time: the past and the present are both video, but the memory is compressed and paired with text, so it is read by its own expert initialized from the video expert.

\noindent\textbf{Evaluating in robotic manipulation.}
Simulation benchmarks make manipulation policies comparable under shared tasks and seeds.
RoboTwin~2.0~\cite{chen2025robotwin2} generates bimanual tasks at scale with strong domain randomization, and RoboDojo~\cite{chen2026robodojo} unifies simulated and real-world evaluation of generalist policies, with memory as one of several dimensions.
Such benchmarks mainly test whether a policy acts correctly on what it currently observes, and do not isolate the need to recall the past.
RMBench~\cite{chen2026rmbench} fills this gap with nine memory-dependent tasks on RoboTwin~2.0, graded by memory complexity from recalling a single item to tracking several, and we evaluate on it.

\section{Implementation Details}
\label{sec:supp_impl}

\cref{tab:supp_hparams} records the model architecture and training configuration of \modelname, building on the joint video--action MoT backbone of Fast-WAM-J~\cite{yuan2026fastwam} with the Wan2.2-5B video transformer~\cite{wan2025wan} and frozen T5 text encoder~\cite{raffel2020t5}.
\memdit is initialized from \videodit, and all three experts are fine-tuned jointly across all nine RMBench~\cite{chen2026rmbench} tasks under the same optimization schedule used in our controlled architecture ablations.
We swap the red and blue channels of the simulator images to match the channel order of the training data.

\begin{table*}[t]
  \centering
  \caption{\textbf{Architecture and training configuration.}
  The memory-free Fast-WAM-J baseline, the in-backbone concatenation baselines, and all \modelname ablation variants ($K{=}0,16$) share the same optimization recipe, loss weights, and training schedule.}
  \label{tab:supp_hparams}
  \small
  \setlength{\tabcolsep}{8pt}
  \begin{adjustbox}{max width=\textwidth}
  \begin{tabular}{ll}
    \toprule
    Item & Configuration \\
    \midrule
    VideoDiT & Wan2.2-5B DiT: 30 layers, width 3072, FFN 14336 \\
    ActionDiT & 30 layers, width 1024, FFN 4096 \\
    MemoryDiT & copy of VideoDiT incl.\ patch and text embedding, no output head, $\tau{=}0$ \\
    Attention & 24 heads $\times$ 128 channels in all experts \\
    VAE & Wan2.2, 48 channels, $4\times$ temporal, $16\times$ spatial \\
    Observation & 3 views of $240{\times}320$ in a $384{\times}320$ mosaic \\
    Video tokens & patch $1{\times}2{\times}2$, 120 tokens per latent frame \\
    Training window & 33 frames (9 latent frames), 32 actions \\
    Action / state & 14-D joint positions \\
    Memory & first and latest frame (120 tokens each), $K{=}16$ keyframes (48 visual + 16 text) \\
    Keyframe pooling & $4{\times}4$ cells per camera region \\
    Descriptor & T5, 16 tokens; Qwen3.8-27B head-view captions at training and test time \\
    Loss weights & $\lambda_a{=}\lambda_v{=}1$ \\
    Trainable & all experts, action and state encoders, action head \\
    Optimizer & AdamW, lr $5{\times}10^{-5}$, weight decay 0.01 \\
    Schedule & 5\% linear warm-up, cosine decay, 20 epochs \\
    Batch & 128 \\
    Hardware & 8 GPUs, bf16, DeepSpeed ZeRO-1 \\
    Inference & 10 denoising steps, horizon 32, execute 24 \\
    \bottomrule
  \end{tabular}
  \end{adjustbox}
\end{table*}

\subsection{Online Execution}
\label{sec:supp_inference}

\cref{alg:inference} summarizes the required ordering of memory construction and action execution.
The recent reference frame at $t-32$ must already have been retained when a replanning step begins; it cannot be acquired retrospectively while executing the next action chunk.
Because a keyframe captured at $t=kH_e$ is only eligible for retrieval once $t_j \le t-32$ (two replanning intervals later), VLM keyframe captioning and T5 encoding for $(z_t,c_k,t)$ are scheduled asynchronously in parallel with action execution so that $c_k$ is ready before the keyframe enters the active memory window.

\begin{algorithm}[t]
  \caption{\modelname online execution}
  \label{alg:inference}
  \begin{algorithmic}[1]
    \State Clear retained observations and keyframe history $\mathcal K$
    \For{$k=0,1,2,\dots$}
      \State $t\gets kH_e$; observe $o_t,q_t$; encode $z_t$
      \If{$t=0$}
        \State Retain $z_t$ as the first-frame latent
      \EndIf
      \State Retrieve and encode retained $o_{t-32}$ if $t\ge32$; otherwise mask the reference slot
      \State Select the last $K$ keyframes with $0<t_j\le t-32$ in chronological order
      \State Assemble full-resolution frames and visual--textual keyframes
      \State Run \memdit once; cache layerwise keys and values
      \State Jointly denoise future video and 32 actions for 10 steps
      \State Commit $(z_t,c_k,t)$ to $\mathcal K$ when the keyframe descriptor is available
      \State Execute the first 24 actions; retain observations needed as references at later replanning times
    \EndFor
  \end{algorithmic}
\end{algorithm}

\section{Per-Task Breakdown of Architecture Ablations}
\label{sec:supp_results}

\begin{table*}[t]
  \centering
  \caption{\textbf{Per-task breakdown of nine-task architecture and keyframe ablations.} Success rates (\%) across all nine RMBench tasks and group macro-averages ($M(1)$ Avg., $M(n)$ Avg., and Avg-9) for the memory-free Fast-WAM-J backbone, the in-backbone anchor-concatenation baseline ($K{=}0$), in-backbone heterogeneous memory concatenation ($K{=}16$), the anchor-only ablation of \modelname (w/o keyframes, $K{=}0$), and full \modelname ($K{=}16$).}
  \label{tab:supp_ci}
  \small
  \setlength{\tabcolsep}{4.0pt}
  \begin{adjustbox}{max width=\textwidth}
  \begin{tabular}{lc cccccc ccccc c}
    \toprule
    & & \multicolumn{6}{c}{$M(1)$} & \multicolumn{5}{c}{$M(n)$} & \\
    \cmidrule(lr){3-8}\cmidrule(lr){9-13}
    Variant & Input & Observe & Rearr. & Put-back & Swap-B & Swap-T & Avg. & Battery & Ranking & Cover & Press & Avg. & Avg-9 \\
    \midrule
    Fast-WAM-J (no memory) & None & 14\% & 16\% & 0\% & 0\% & 12\% & 8.4\% & 30\% & 0\% & 0\% & 0\% & 7.5\% & 8.0\% \\
    \midrule
    Fast-WAM-J + frame concat & 2 anchors ($K{=}0$) & \textbf{47\%} & 82\% & \textbf{100\%} & 26\% & \textbf{100\%} & 71.0\% & 31\% & 50\% & 81\% & 0\% & 40.5\% & 57.4\% \\
    Fast-WAM-J + heterog.\ concat & Anchors + $K{=}16$ & 42\% & 84\% & 62\% & 45\% & 92\% & 65.0\% & 10\% & 7\% & 45\% & 0\% & 15.5\% & 43.0\% \\
    \midrule
    \modelname w/o keyframes & 2 anchors ($K{=}0$) & 36\% & 91\% & \textbf{100\%} & 71\% & 91\% & 77.8\% & \textbf{39\%} & 42\% & 79\% & 0\% & 40.0\% & 61.0\% \\
    \rowcolor{mygray2}
    \modelname (ours) & Anchors + $K{=}16$ & \textbf{47\%} & \textbf{100\%} & \textbf{100\%} & \textbf{88\%} & \textbf{100\%} & \textbf{87.0\%} & 37\% & \textbf{79\%} & \textbf{99\%} & \textbf{3\%} & \textbf{54.5\%} & \textbf{72.6\%} \\
    \bottomrule
  \end{tabular}
  \end{adjustbox}
\end{table*}

\cref{tab:supp_ci} reports per-task success rates across all nine RMBench tasks for the memory-free Fast-WAM-J backbone, the two in-backbone concatenation baselines, and the two \modelname variants under the same nine-task co-training recipe.
Without historical memory, Fast-WAM-J reaches only 8.0\% Avg-9 and fails completely (0\%) on \task{Put-Back-Block}, \task{Swap-Blocks}, \task{Blocks-Ranking-Try}, \task{Cover-Blocks}, and \task{Press-Button}.
Under matched two-frame anchors ($K{=}0$), moving history from \videodit into \memdit raises the single-item $M(1)$ average from 71.0\% to 77.8\%, driven by a 45-point gain on \task{Swap-Blocks}.
Adding the 16 pooled visual--textual keyframes ($K{=}16$) inside \videodit lowers Avg-9 from 57.4\% to 43.0\% and degrades multi-item $M(n)$ performance to 15.5\%, whereas routing the same heterogeneous memory through \memdit lifts the $M(n)$ average to 54.5\% and overall Avg-9 to 72.6\%.

\section{Memory Token Scaling and Latency}
\label{sec:supp_efficiency}

The main paper's efficiency table summarizes the allocated memory-token budget, forward-pass counts, and median wall-clock replanning latency on a single GPU.
Because \modelname pre-allocates fixed-shape slot tensors (240 tokens for $K{=}0$ and 1,264 tokens for $K{=}16$) and masks unfilled slots before they become eligible, tensor shapes and per-replan latency remain constant across replanning steps ($n{=}1$ to $n{=}32$) without dynamic reallocation.
While 240 anchor tokens add minimal cost when concatenated into \videodit (1.03\,s), concatenating the full 1,264-token heterogeneous memory ($K{=}16$) into \videodit processes all historical tokens across 10 denoising passes (1.68\,s); decoupling them into \memdit with single-pass K/V caching reduces per-replan latency to 1.18\,s.

\section{Additional Real-Robot Rollouts}
\label{sec:supp_real}

\begin{figure*}[t]
  \centering
  \includegraphics[width=\linewidth]{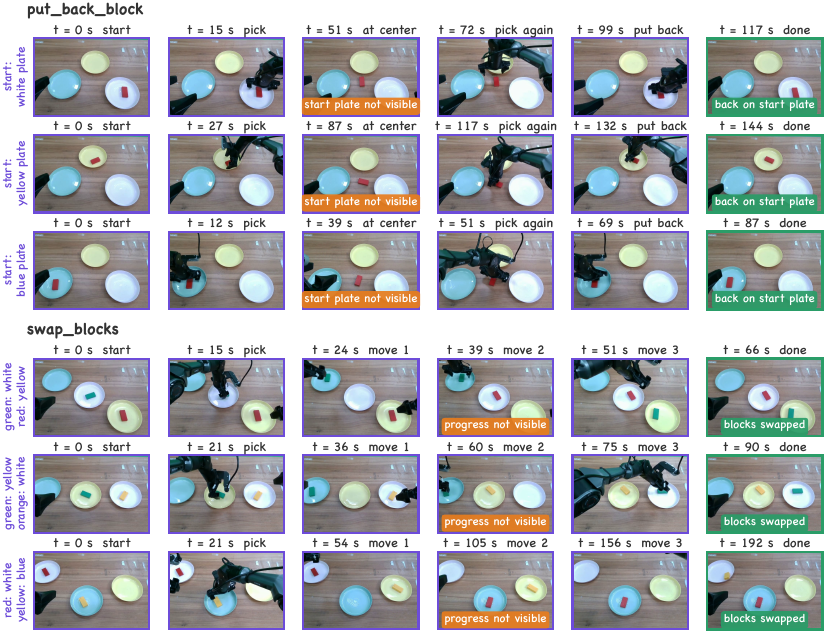}
  \caption{\textbf{Real-robot rollouts across all three initial layouts per task} (head camera; keyframes at the marked times, in seconds).
  Orange marks states where the current image does not determine the next action: in \task{Put-Back-Block}, the block at the center no longer shows which plate it came from; in \task{Swap-Blocks}, every intermediate state shows two blocks and one empty plate.
  Green marks the final state; all six rollouts complete the task.}
  \label{fig:supp_real_rollouts}
\end{figure*}

\cref{fig:supp_real_rollouts} shows representative head-camera rollouts across all three initial plate configurations for both real-world tasks (\cref{sec:exp_real} of the main paper).
In all six configurations, \modelname reliably disambiguates visually identical intermediate states by attending to the historical memory encoded in \memdit.

\section{Limitations and Future Work}
\label{sec:supp_limitations}

Tasks that require counting over hundreds of steps or grounding a remembered object in a precise grasp remain challenging.
\memdit adds the parameters of a second video expert, and keyframe descriptors use a VLM at test time.
Learned state descriptions and broader open-world deployment are natural next steps.

\end{document}